\documentclass[journal]{IEEEtran}
\usepackage{amsmath,amssymb,dsfont,graphicx,booktabs,cite,url}
\usepackage[hidelinks]{hyperref}

\begin{document}
\title{SCGNav: Spatial Cognition-Guided Object Goal Navigation with Vision-Language Models}
\author{Wei~Li, Zhaoyang~Zhang, Jiarong~Lian, Yishan~Gao, Ruizhi~Chen\textsuperscript{*}\\[0.35em]
  {\normalsize The Chinese University of Hong Kong, Shenzhen}}
\maketitle
\begin{abstract}
Object goal navigation in unseen environments requires an agent to turn semantic priors into actionable search decisions from incomplete visual observations. We formulate this conversion as a closed-loop grounding problem and present a visual navigation harness that coordinates perception and action through semantic evidence, geometric constraints, and active recheck feedback. Goal-conditioned evidence first schedules routine object detection and is then grounded in frontiers using bearing, visibility, and path constraints. Hierarchical semantic prioritization and within-tier geometric selection determine exploration goals. After a candidate is detected, an instance-locked active recheck uses new observations to assess category, instance consistency, and proximity. If the recheck fails, the agent can resume a valid exploration task. All mechanisms are realized with fixed pretrained models, reusing a local Qwen3-VL-8B-Instruct model for semantic inference, VLM candidate verification, and on-demand active rechecks without additional ObjectNav policy training, so that each decision remains traceable to its supporting evidence. The system achieves SR/SPL of 78.50\%/40.10\% on HM3D-v2 and 47.56\%/22.29\% on MP3D.
\end{abstract}

\section{Introduction}

Object goal navigation (ObjectNav) is a fundamental embodied AI task in which an agent uses egocentric observations to locate an instance of a specified category in an unseen environment~\cite{ref14}. Compared with PointGoal Navigation, ObjectNav also requires semantic understanding of the surroundings. A visible target can often be localized with object detection and local planning. The main difficulty arises when the target is out of view and the agent must infer where it is likely to be from the available context. ObjectNav therefore requires both perception and reasoning.

Recent ObjectNav methods broadly follow end-to-end learning or modular navigation. End-to-end methods typically use reinforcement or imitation learning to map visual observations to actions~\cite{ref15,ref19,ref20}. They learn search behavior by encoding navigation policies and semantic priors in network parameters. This can require substantial training data and make individual decisions difficult to interpret. Long-horizon memory and transfer from simulation to real environments also remain challenging. Modular systems separate semantic mapping, exploration, and motion planning~\cite{ref2,ref3,ref22}, combining geometric planning with learned perception. This separation makes decisions easier to inspect and components easier to adapt. Exploration strategies that rely primarily on geometry, however, make limited use of semantic relationships when reasoning about unexplored space.

Human navigation illustrates how semantic context can guide search. In an unfamiliar home, a kitchen is a more plausible place to look for a refrigerator than a bedroom. Such judgments use knowledge of objects, functional regions, and their relationships~\cite{ref6}, allowing search effort to be directed toward plausible locations. We call the process of excluding or deprioritizing regions lacking goal-related evidence before costly detection or detailed exploration early semantic rejection. Recent work uses large language models (LLMs) and vision-language models (VLMs) to extract goal-related cues, construct semantic score maps, and select exploration directions based on object and room relationships~\cite{ref4,ref5,ref26,ref31,ref35}. Three challenges remain. First, semantic cues are often used to score locations, while decisions about when to invoke object detection receive less explicit attention. Second, coordinates or motion commands produced directly by a VLM may be geometrically infeasible, so semantic evidence must be linked to reachable exploration goals. Third, a detected candidate may be incorrect. The robot must therefore verify the candidate before stopping and retain enough exploration state to resume search if confirmation fails.

We address these challenges with a cognitively guided, closed-loop ObjectNav framework (Fig. 1) that uses goal-conditioned semantic evidence to decide when to detect objects, where to explore, and when to stop or resume search. Rather than offloading the entire navigation pipeline to a VLM, we decouple high-level semantic reasoning from spatial execution: the VLM is restricted to semantic inference and verification, while geometric constraints and action generation are handled by deterministic mapping and planning modules. Our contributions are threefold:

\begin{itemize}

\item \textbf{Early semantic rejection mechanism for navigation.} We distinguish environment cues, associated object instances, and passage cues, and use the same distinction at two decision points in the control loop. For detection scheduling, environment or instance cues justify inspecting the current observation, whereas passage-only evidence defers routine detection and continues exploration. For exploration, the same distinction deprioritizes frontiers with negative or passage-only evidence before any geometric filtering is performed. In both cases, semantic evidence decides where costly operations are not worth spending effort, so that detection and search resources are allocated before geometry is evaluated.

\item \textbf{Semantic--geometric collaborative frontier selection.} We associate evidence from specific views with map frontiers using bearing, visibility, and path feasibility constraints. A semantic hierarchy prioritizes evidence types, and within-tier geometric filtering choose frontiers based on evidence coverage, path cost, and geometric information gain. This process connects the VLM's semantic judgment to a frontier deemed reachable by the current map and planner.

\item \textbf{Recoverable target confirmation module through instance-locked active recheck.} After VLM Candidate Verification, a spatial instance lock associates the candidate with subsequent observations during approach. An active recheck uses fresh observations to assess category support and instance consistency. The decision to issue STOP also requires the robot to be sufficiently close to the tracked instance. If the active recheck fails, the system releases the lock and resumes the saved exploration path if it remains feasible. This links candidate verification, stopping, and failure recovery within one control loop.

\end{itemize}

\section{Related Work}

ObjectNav requires an agent to combine category semantics, observation history, and motion decisions in unknown layouts. The central challenges are searching when the target is out of view and deciding reliably when to stop after finding a candidate. In contrast to point-goal baselines such as DD-PPO~\cite{ref1}, the agent must search for a category in space.

\subsection{Learning-Based Search and Spatial Memory}

Early target-driven navigation jointly encoded the goal and current visual state in a policy trained by reinforcement learning~\cite{ref15}. VTNet~\cite{ref17} modeled objects, image regions, and their spatial relationships to improve visual discrimination between navigation directions. Such systems learn search behavior from interaction, but a particular acceptance or rejection decision can be difficult to trace to its evidence.

Training data and optimization influence search capability. Habitat-Web~\cite{ref18} learns behaviors such as looking around and inspecting entrances from large-scale demonstrations. PIRLNav~\cite{ref19} combines imitation pretraining with reinforcement learning fine-tuning, and OVRL-V2~\cite{ref20} improves a general navigation architecture through visual pretraining and policy learning. These studies highlight the roles of search experience and spatial representation. Our system retains pretrained perception and explicitly orchestrates online search and recovery without training a navigation policy on ObjectNav trajectories.

Spatial memory provides another route to long-horizon search. CMP~\cite{ref16} aggregates egocentric observations into a top-down representation and plans on an incomplete map. RIM~\cite{ref21} recurrently integrates observations into an implicit map and uses auxiliary tasks to strengthen geometric and semantic reasoning. We maintain an inspectable occupancy map, persistent frontier identifiers, and a spatial instance lock to keep semantic evidence, execution goals, and verification outcomes consistent over time.

\subsection{Explicit Maps and Semantically Guided Exploration}

Modular methods formulate search as long-term goal selection on a map by separating spatial representation, exploration goals, and local control. SemExp~\cite{ref2} organizes goal-directed exploration on a semantic map, PONI~\cite{ref3} learns potential functions for ObjectNav, and 3D-Aware ObjectNav~\cite{ref22} integrates three-dimensional point clouds to coordinate exploration and recognition. SGM~\cite{ref23} infers unobserved semantic layouts through self-supervised map reconstruction. These methods improve search through policy learning, potential target distributions, or three-dimensional representations under different training and information assumptions.

Methods without task-specific training use pretrained models to inform exploration. CoW~\cite{ref24} combines open-vocabulary localization with classical exploration. Semantic Frontiers~\cite{ref25} grounds language priors in geometric frontiers through occupancy, semantic point clouds, and scene graphs. VLFM~\cite{ref4} constructs a goal-conditioned value map from vision-language similarity. BeliefMapNav~\cite{ref34} fuses semantic priors and observations in a three-dimensional voxel belief map, and OpenFMNav~\cite{ref35} extracts candidate goals from language and builds a semantic score map for open-set search. We distinguish environmental cues, associated instances, and entrances, then test their compatibility with actual frontiers through bearing, visibility, and path constraints.

\subsection{Foundation Model Reasoning and Cognitive Navigation}

Foundation models bring contextual and commonsense knowledge into online search. ESC~\cite{ref26} encodes object-room associations as soft logical constraints. LGX~\cite{ref27} uses a language model to select search directions from observations, and InstructNav~\cite{ref5} combines language planning with multi-source value maps. SG-Nav~\cite{ref31} retains object, group, and room relationships in a 3D scene graph. UniGoal~\cite{ref7} represents the goal and scene as graphs and changes strategies according to their match. Our VLM outputs goal-conditioned evidence with view provenance, which deterministic geometric rules use to generate exploration goals.

Cognitive states and history can also structure navigation. CogNav~\cite{ref28} models the transition from exploration to recognition through cognitive states and heterogeneous maps. History-augmented VLM navigation~\cite{ref29} adds action history to prompts to discourage repetitive decisions. GOAT~\cite{ref30} considers multiple goal modalities and continuing tasks. BSC-Nav~\cite{ref6} organizes landmark, route, and survey knowledge for structured retrieval. Our online map and frontier history support the current search, particularly the recovery of unfinished exploration after a target hypothesis is invalidated.

SysNav~\cite{ref12} separates semantic reasoning, room-level planning, and motion execution. ApexNav~\cite{ref33} combines adaptive exploration with multi-frame target-centric fusion, while WMNav~\cite{ref32} coordinates decisions through world-model predictions, observation feedback, and memory. These systems illustrate the importance of defining how foundation model reasoning interfaces with spatial execution.

\subsection{Active Recheck and Closed-Loop Control}

A detected candidate must still be confirmed before termination. SG-Nav~\cite{ref31} uses re-perception to correct errors, UniGoal~\cite{ref7} links verification to stage transitions, and Chain-of-Search~\cite{ref13} verifies targets during approach.  Our emphasis is on how detection scheduling, spatial grounding, instance consistency, and recovery interact within one control loop.

The main distinction is where semantic inference affects the control loop. SysNav~\cite{ref12} places VLM guidance at the room level, while ApexNav~\cite{ref33} adapts exploration to cue strength and maintains target-centric memory for recognition. SG-Nav~\cite{ref31} reasons over object, group, and room relationships in a 3D scene graph and uses re-perception to correct errors. VLFM~\cite{ref4} selects frontiers using a language-grounded value map. Our framework uses view-specific evidence first to schedule routine object detection and then to select a reachable frontier through explicit geometric association. It links the resulting search process to instance-locked active rechecking and recovery, so a rejected candidate can return control to unfinished exploration.

\section{Proposed Method}

Semantic priors can narrow search, although the current observation may offer little support for them. Visual detection supplies local candidates whose category and location can both be wrong. Thus, we develop a closed-loop visual navigation harness that organizes evidence, constrains it geometrically, and uses active feedback to revise hypotheses while maintaining exploration.

\subsection{Problem Definition and Framework Overview}

Given a target category $g$, the agent starts in an unseen indoor environment and uses a stream of RGB-D observations and pose estimates to locate any instance of that category. The observation at time $t$ is

\begin{equation}
o_t=(I_t,D_t,T_t),\quad T_t=(R_t,\chi_t)\in\mathrm{SE}(3)
\tag{1}\label{eq:1}
\end{equation}

Where, $I_{t}$ is the RGB image, $D_{t}$ is the synchronized depth image, and $T_{t}$ is the full 3D robot pose. The terms $R_{t}\in\mathrm{SE}(3)$ and $\chi _{t}\in \mathbb R^{3}$ denote rotation and translation. The planar position $p_{t}=(x_{t},y_{t})$ and heading $\phi _{t}$ are derived from the pose. The agent executes navigation, observation, and stop actions, and the evaluator determines success according to the task definition. Target locations and environmental priors are unavailable in advance, and the occupancy map is updated online. The Problem is how to use goal-conditioned commonsense reasoning to generate explainable, verifiable, and recoverable  embodied navigation decisions?

\begin{figure*}[!t]
\centering
\includegraphics[width=1\linewidth]{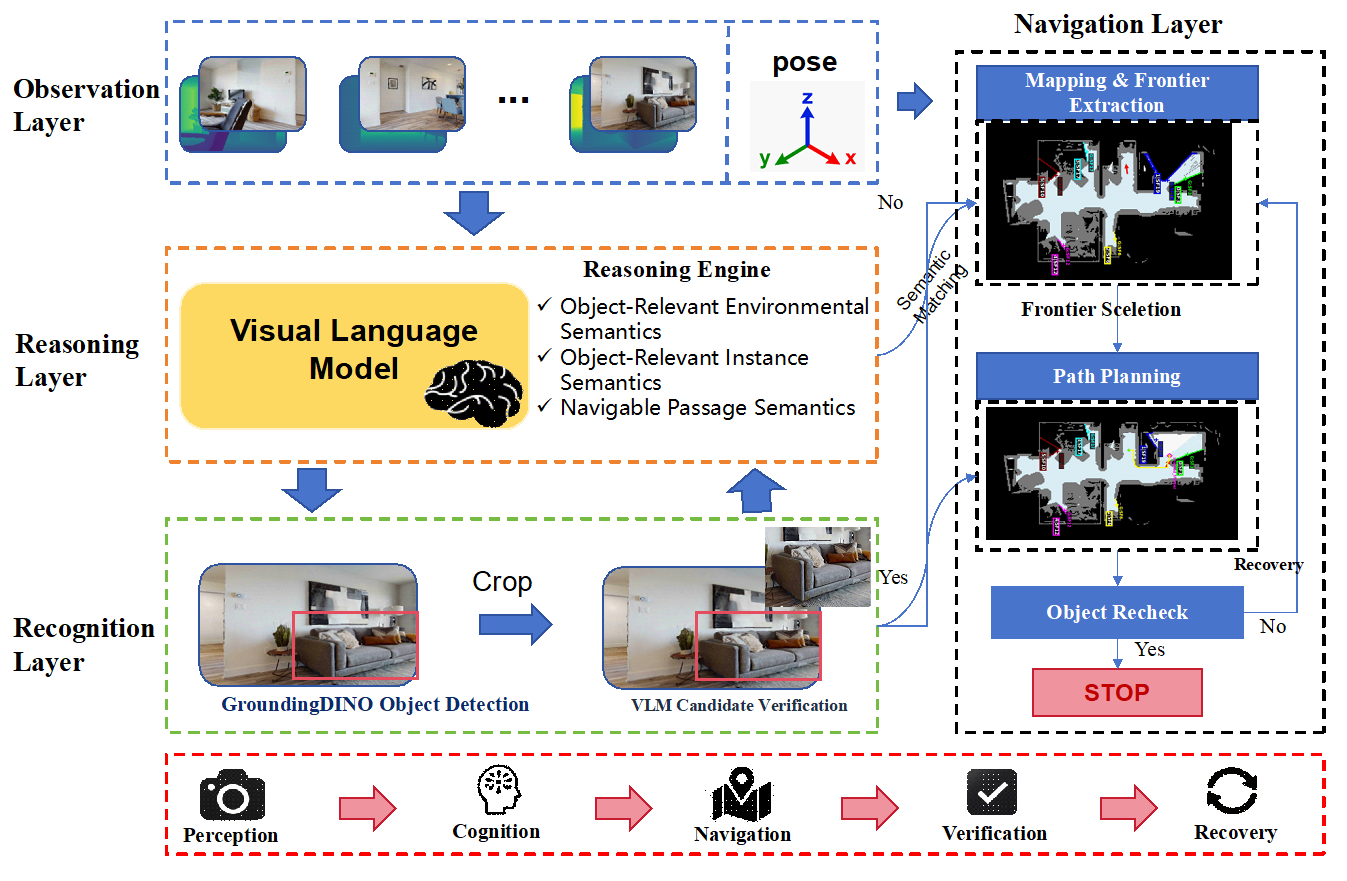}
\caption{Closed-loop object  navigation. RGB-D observations and pose feed semantic reasoning and occupancy mapping. The VLM supplies goal-related evidence, GroundingDINO performs object detection, followed by VLM candidate verification, and the map supports frontier selection and path planning. The active recheck determines whether to stop or resume exploration.}\label{fig:1}
\end{figure*}

The framework in Fig. 1 separates visual inference from motion execution. The reasoning layer generates goal-related evidence, the recognition layer runs object detection and VLM candidate verification, and the navigation layer grounds evidence, selects frontiers, and executes paths. The active recheck feeds back into exploration to support recovery.

The VLM provides semantic categories, source views, and coarse bearings. Mapping and planning determine whether the cues correspond to reachable locations. Confirmation combines fresh visual evidence, instance association, and proximity. The default implementation uses local Qwen3-VL-8B-Instruct~\cite{ref9} for semantic inference, VLM candidate verification, and on-demand active rechecks, GroundingDINO~\cite{ref8} for object detection, and geometric planning for actions. Model weights remain fixed and no ObjectNav trajectories are used for policy training.

Following the idea of applying semantic reasoning at appropriate spatial levels in SysNav~\cite{ref12}, we assign the VLM semantic evidence generation and candidate assessment. The spatial interface explicitly associates evidence with frontiers. Appendix A describes occupancy grid construction.

\subsection{Early Semantic Rejection Mechanism}

\subsubsection{Semantic Evidence based on Goal Priors}

A goal prior is useful for search when supported by current observations. For example, a bathroom and a washbasin offer evidence at different scales when searching for a toilet, while a passage offers an opportunity to obtain new observations.This motivates us to organize goal-related evidence by spatial scope,  rather than treating a single semantic score as support, we design a spatial-scope semantic hierarchy that assigns environment, instance, and passage cues to different search levels, and treats negative evidence as an explicit category rather than the absence of support. At time $t$, we distinguish goal-relevant environments $E_{t}$, associated instances $O_{t}$, negatively related environments $N_{t}$, and passage cues $P_{t}$. The goal prior is expressed as,

\begin{equation}
P_g=(E_t,O_t,N_t,P_t)
\tag{2}\label{eq:2}
\end{equation}

The resulting semantic evidence $\mathcal{E}_{t}$ is expressed as

\begin{equation}
\mathcal E_t=\pi(P_g,g)
\tag{3}\label{eq:3}
\end{equation}

Where, $\pi$ denotes VLM inference. Each accepted evidence item $\mathcal{E}_{t}$ retains structured provenance:

\begin{equation}
\mathcal E_t=(\kappa,c,v,h),\quad h\in\{\mathrm{left},\mathrm{center},\mathrm{right}\}
\tag{4}\label{eq:4}
\end{equation}

The fields $\kappa$, $c$, $v$, and $h$ denote evidence type, semantic category, source view, and discrete horizontal image position, respectively. The representation ties each semantic judgment to the observation that supports it, allowing subsequent geometric checks.

Environment cues support region-level search, associated instances support local search, and passage cues indicate directions in which exploration can continue. Because negative environmental evidence is admitted only for a clear, distinct functional region, occluded, partially visible, and mixed-use spaces remain explicitly unknown rather than negative. This separation between missing support and negative evidence prevents incomplete observations from being treated as evidence of target absence, and keeps the target lock consistent with the kind of support actually available.

\subsubsection{Semantic Reasoning Before Object Detection}

\begin{figure*}[!t]
\centering
\includegraphics[width=1\linewidth]{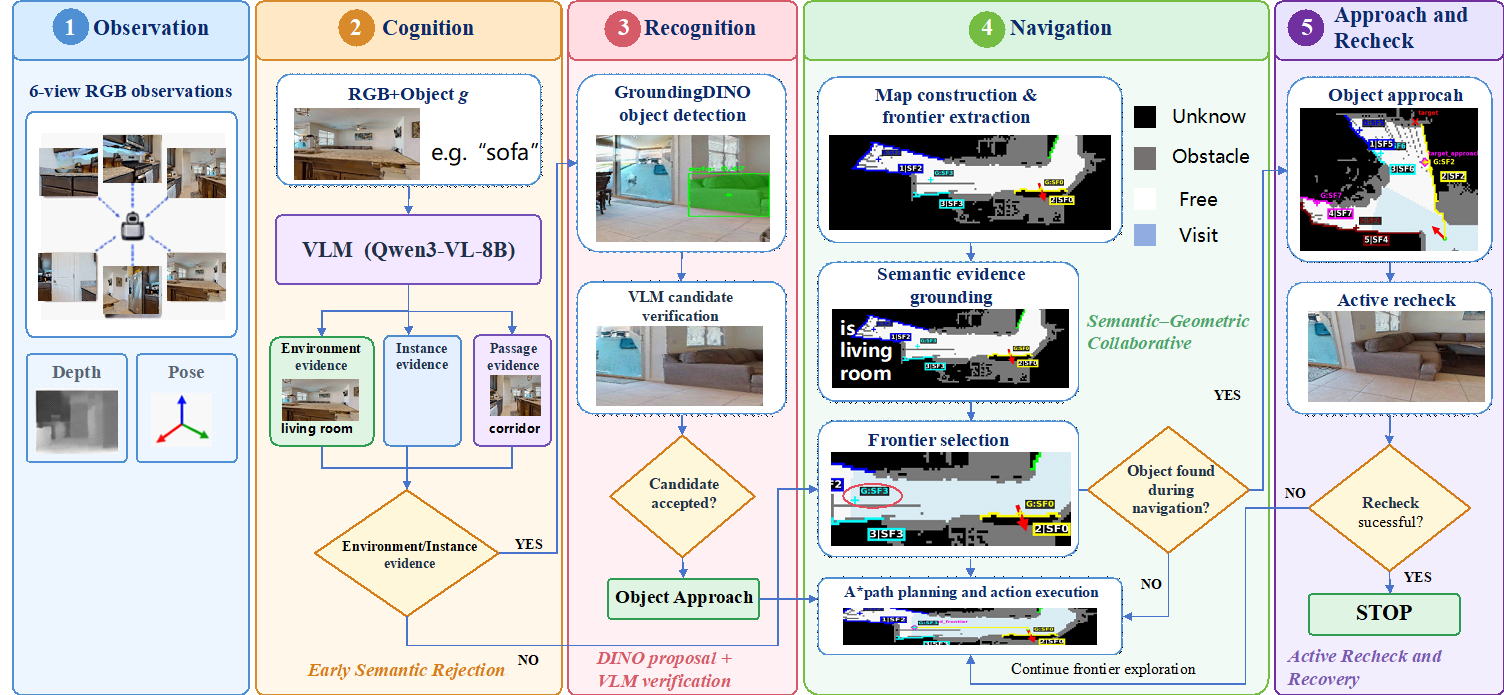}
\caption{Navigation workflow driven by grounded semantic evidence. Multi-view observations yield environment, instance, and passage cues. Early semantic rejection schedules object detection, and semantic-geometric collaborative links evidence to reachable frontiers. A candidate that passes VLM candidate verification can trigger an approach and active recheck. If the active recheck fails, the robot resumes frontier exploration.}\label{fig:2}
\end{figure*}

Routine object detection is typically executed only when the current observation contains the target or a related instance. Therefore, we design an evidence gate as the trigger point for early semantic rejection. The gate depends on the presence of environment or associated-instance evidence:

\begin{equation}
G_t=\mathds{1}[E_t\cup O_t\ne\emptyset]
\tag{5}\label{eq:5}
\end{equation}

The indicator $\mathds{1}[\cdot ]$ equals 1 when its condition holds and 0 otherwise.  When $G_{t}=1$, at least one supporting cue is present and the system triggers routine object detection. When $G_{t}=0$, it prioritizes acquiring new observations. The gate schedules perception from the available evidence.

\subsection{Object Detection}

We design a two-stage detection scheme in which GroundingDINO performs object detection and VLM candidate verification checks the proposed categories against visual context. This scheme extends early semantic rejection from scheduling to candidate screening, once the evidence gate admits a view, the verifier rejects candidates that the visual context does not support before any approach action is committed. Rejecting an unsupported candidate at this stage therefore avoids spending approach actions on candidates that would later be discarded, and keeps detection effort proportional to the semantic support actually present. Let $b_{i}$ be a candidate box and $s_{i}$ its detection score. The candidate set is:

\begin{equation}
B_t=\{b_i:i\in\{1,\ldots,n_t\},s_i>\tau_d\}
\tag{6}\label{eq:6}
\end{equation}

Where, $n_{t}$ is the number of detector outputs, $b_{i}$ is a box in pixel coordinates, $s_{i}\in [0,1]$, and $\tau _{d}\in [0,1]$ is the threshold. Equation (6) retains scores strictly above the threshold. Appendix B provides the detection settings.

During VLM candidate verification, the VLM examines the annotated full observation and a local crop, with adjacent views when applicable. Full and adjacent views provide context to resolve ambiguity, while the crop preserves instance detail. For candidate $b_{i}$, VLM candidate verification is shown as:

\begin{equation}
v_{i,t}=\mathcal V(I_t,b_i,C_{i,t},A_{i,t},g)\in\{0,1\}
\tag{7}\label{eq:7}
\end{equation}

Where, $C_{i,t}$ is the candidate crop, $A_{i,t}$ is the set of adjacent views supplied by the current branch, and $g$ is the goal category. When $v_{i,t}=1$ indicates that the candidate passed VLM  verification. The operator $\mathcal{V}$ denotes inference.

Candidates that pass VLM  verification are projected onto the map using synchronized depth and pose. The system checks target memory and positional conflicts across views before establishing a lock containing location, detection bearing, and the initial detector score. Let $i_{0}$ be the candidate index at lock creation. The lock is

\begin{equation}
\Lambda_t=(p_{o,t},\vartheta_{o,t},s_{i_0})
\tag{8}\label{eq:8}
\end{equation}

Where, $p_{o,t}$ is the current map projection, $\vartheta _{o,t}$ is the bearing from the detection position toward the target, and $s_{i_0 }$ is the detector score recorded when the lock was established. Valid later observations may update the projection and viewing direction.

The lock also supports target memory. When active recheck fails, the system records the rejection according to the failure type to discourage repeated detections of the same rejected instance. The lock lets subsequent observations test the same candidate and avoids merging spatially distinct instances of the same category. The projected candidate guides navigation, while success is determined separately. Object detection can run at frontier waypoints under semantic control and during travel to a waypoint.

\subsection{Semantic--Geometric Collaborative Frontier Selection for Navigation}

We design a semantics-geometry collaborative frontier selection method that determines exploration goals in two stages. The semantic stage ranks frontiers by the type of evidence they carry, so that search is directed toward regions the goal prior deems plausible. The geometric stage then selects an executable goal within the chosen semantic tier by comparing path cost and the expected value of new observations. This two-stage design keeps semantic relevance and geometric cost coupled: semantics decides where to search, and geometry decides which reachable frontier best realizes that search.

\subsubsection{Spatial Grounding of Semantic Evidence}

Semantic reasoning operates on RGB observations, while navigation takes place in map coordinates. A cue in one direction can refer to regions on either side of a wall. We therefore establish a multi-source association between semantic evidence and frontiers, which combines bearing consistency, visibility overlap, and path feasibility to determine whether a cue can be grounded onto a reachable frontier.

First, we map the image location of an evidence item to a coarse bearing. Let $\varphi _{v}$ be the center bearing of the source view and $\alpha$ the horizontal field of view. The mapping $u(h)$ encodes left, center, and right as $-$1, 0, and 1, respectively. The evidence bearing $\theta _{\mathcal{E}_{t}}$ is

\begin{equation}
\theta_{\mathcal E_t}=\varphi_v+\frac{\alpha\cdot u(h)}{3}
\tag{9}\label{eq:9}
\end{equation}

We use $u(left)=-1$, $u(center)=0$, $u(right)=1$, and $\alpha =79^\circ$. Equation (9) provides the bearing constraint.

Next, we estimate how much of the frontier is visible in the source view. Let $P_{f}$ be the grid cells of frontier $f$, and $V_{t}(v,f)$ the subset within view $v$ that is unoccluded from the agent. The visibility overlap is,

\begin{equation}
\omega_t(f)=\begin{cases}\dfrac{|V_t(v,f)|}{|P_f|}& |P_f|>0\\
[3pt]0&|P_f|=0\end{cases}
\tag{10}\label{eq:10}
\end{equation}

The resulting overlap satisfies $\omega _{t}(f)\in [0,1]$.

Let $\mathcal{F}_{t}$ be the current frontier memory, $\mathcal{F}_{t}^{\mathrm{valid}}$ its unvisited subset with valid navigation points, and $\theta _{f}$ is the frontier bearing relative to the current heading. For evidence $\mathcal{E}_{t}$, the set of associated frontiers $\mathcal{G}_{t}(\mathcal{E}_{t})$ is

\begin{equation}
\begin{aligned}\mathcal G_t(\mathcal E_t)=\{f\in\mathcal F_t^{\mathrm{valid}}:\ &\Delta(\theta_{\mathcal E_t},\theta_f)\le\tau_\theta,\\
&\omega_t(f)>0\}\end{aligned}
\tag{11}\label{eq:11}
\end{equation}

The parameter $\tau _{\theta }=30^\circ$ is the bearing difference threshold. Equation (11) gives the geometric association conditions, among the associated frontiers, the system selects the one with the shortest feasible path as the executable goal, so that the final decision is both semantically supported and geometrically reachable.

\begin{figure}[!t]
\centering
\includegraphics[width=1\linewidth]{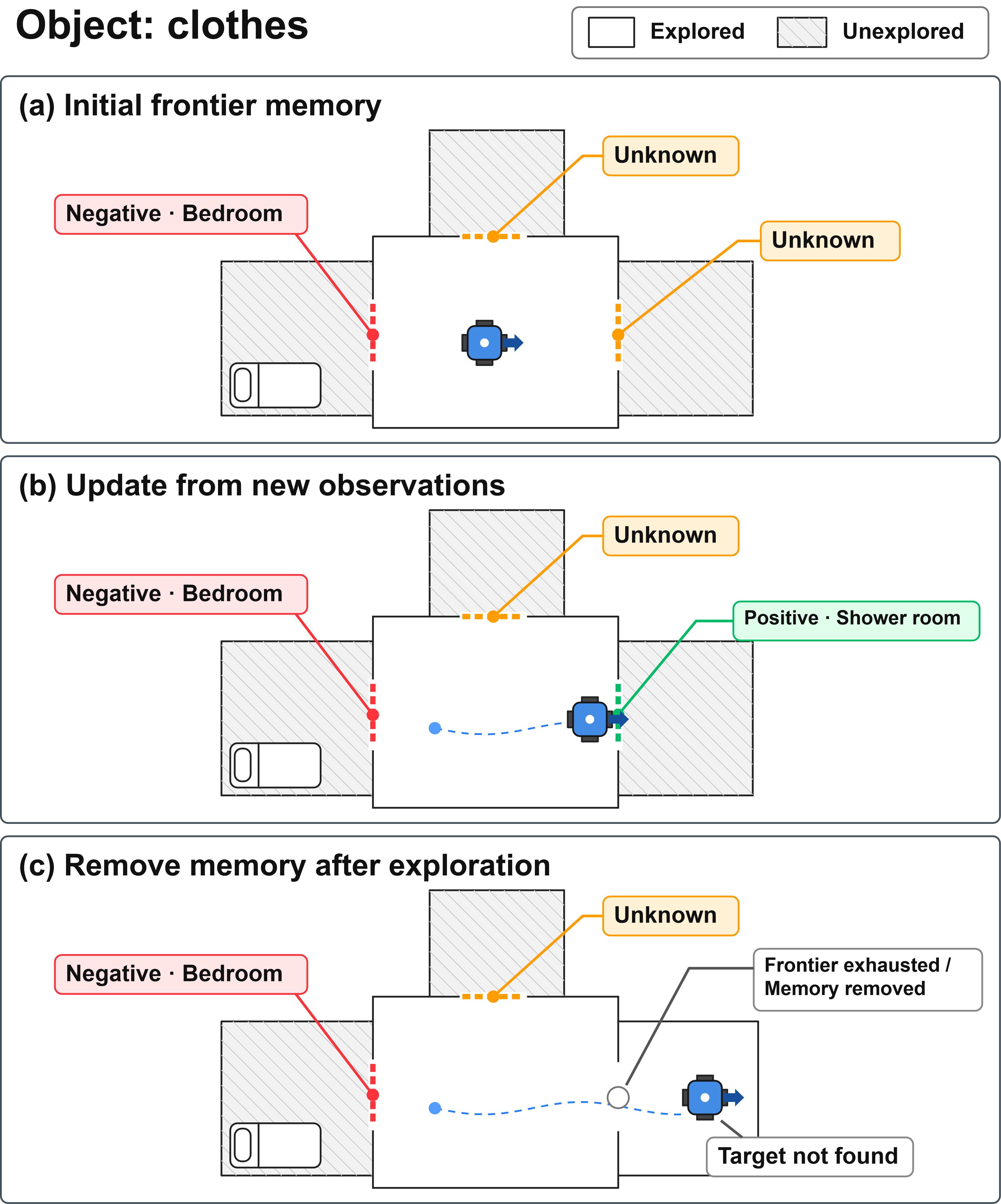}
\caption{Updating and discarding local frontier semantic memory. For the goal category clothes, the robot (a) stores semantic evidence at observed frontiers, (b) updates an unknown frontier to a positively related shower room after obtaining a new view, and (c) removes the local memory when exploration exhausts the frontier without finding the target.}\label{fig:3}
\end{figure}

\subsubsection{Revisable Frontier Semantic Memory}

We maintain frontier memory $\mathcal{F}_{t}$ with associated semantic evidence.The memory supplies navigation points and preserves local directional evidence when a region leaves the field of view. Frontier $f$is marked positive when the current evidence includes a relevant instance or environment match, negative when an unrelated environment is identified, and unknown when a passage cue is available without a clear environment match. Evidence associated with frontier $f$ is updated as exploration proceeds. For example, an unknown passage can be relabeled after the robot crosses a doorway or corridor and observes the space beyond it. When a frontier disappears and the target has not been found, the robot discards the corresponding local memory because that region is no longer an active exploration goal, as shown in Figure 3. Retaining such local evidence for reuse is a possible extension for lifelong or long-term target navigation.

\subsubsection{Evidence Hierarchy}

The semantic stage ranks frontiers by the type of evidence they carry, and this ranking is itself an early semantic rejection over directions. Before any geometric filtering or detection effort is spent, frontiers whose evidence is negative or merely passage-level are pushed to the bottom of the order, so that search effort is committed to directions the goal prior actually supports. Instance cues, functional environments, and passage entrances play different roles, and we order frontiers by the strongest evidence they support: frontiers with positive instance evidence, frontiers with positive environment evidence, unknown passages, and negative passages. This ordering determines where the agent searches next and defers the comparison among equally ranked frontiers to the geometric stage. If no semantic target is feasible, the robot falls back to global geometric exploration. A relevant instance without a matched frontier can still provide a local search fallback through depth projection.

\subsubsection{Within-Tier Geometric Filtering}

Within a semantic tier, candidates may differ in how much evidence they cover and how far they lie, so the geometric stage must choose among them rather than treat them as equivalent. We therefore design a geometric information gain that estimates the unexplored space behind a frontier and augments it with a frontier-support term, so that a candidate is valued both by how much new space it opens and by how much frontier it actually presents. This gain, together with evidence coverage and path length, drives a staged filter that selects an executable goal within the current tier.

\textbf{Geometric information gain.} To measure the exploration potential of a frontier, we estimate the area of unknown space behind it within a bounded range. Let $s$ be the map resolution in meters per cell, and $P_{f}$ the cell set of frontier $f$.We first take the unknown cells in the eight-neighborhood of the frontier as seeds and match each seed to its nearest frontier cell. For each seed, we construct a local fan whose apex is that frontier cell, whose axis points from the frontier cell toward the seed, and whose radius and half-angle are 4m and 45$^\circ$, respectively. Starting from the seeds, we expand through unknown cells in four-connected directions. For each cell to be expanded, we find its nearest seed and check whether the cell lies within the fan associated with that seed. We further check the discrete ray between the cell and its nearest seed and retain the cell only if every sampled cell along the ray is unknown, which prevents the area estimate from leaking across known regions. The retained unknown cells form the set $U_{t}(f)$, and the corresponding area is

\begin{equation}
A_t(f)=s^2\times|U_t(f)|
\tag{12}\label{eq:12}
\end{equation}

This area is then combined with a frontier-support term to form the geometric information gain score.

Equation (13) normalizes the unknown area by a reference fan area. Equation (14) estimates frontier support from the cell count and caps its contribution.

\begin{equation}
\begin{aligned}A_{\mathrm{ref}}&=\max\left(s^2,\frac{\beta}{180^\circ}\pi R^2\right)\\
a_t(f)&=\frac{A_t(f)}{A_t(f)+A_{\mathrm{ref}}}\end{aligned}
\tag{13}\label{eq:13}
\end{equation}

\begin{equation}
\begin{aligned}\ell(f)&=s|P_f|\\
\rho(f)&=\operatorname{clip}\left(\frac{\ell(f)}{\ell_{\mathrm{sat}}},0,1\right)\end{aligned}
\tag{14}\label{eq:14}
\end{equation}

Where, $R=4 m$ is the probing depth, $\beta =45^\circ$ is the fan half-angle, and $\ell_{\mathrm{sat}}=2 m.$ is the support saturation scale. The reference area $A_{\mathrm{ref}}$ is at least one grid cell in area, so the denominator is positive and $a_{t}(f)$ increases with unknown area. The term $\ell(f)$ approximates frontier length from its cell count, and $\rho (f)$ saturates at 1. The geometric information gain is

\begin{equation}
\gamma_t(f)=\operatorname{clip}_{[0,1]}(0.95a_t(f)+0.05\rho(f))
\tag{15}\label{eq:15}
\end{equation}

The unknown area is the primary term, with frontier support providing a secondary contribution. The resulting gain estimates the value of potential spatial observations near the frontier.

\textbf{Staged candidate filtering.} Let $C_{0}$ contain candidates that passed the preliminary checks at the current semantic tier. The term $L_{t}(f)$ is the path length to the frontier in meters, and $w_{t}(f)$ is its directional overlap with the associated evidence after deduplication. Instance and environment candidates are filtered by overlap, path length, and geometric information gain in that order. Equation (16) specifies the retained sets.

\begin{equation}
\begin{aligned}w^*&=\max_{j\in C_0}w_t(j),\\
 C_\omega&=\{f\in C_0:w_t(f)\ge w^*-\varepsilon_\omega\},\\
 L^*&=\min_{j\in C_\omega}L_t(j),\\
 C_L&=\{f\in C_\omega:L_t(f)\le L^*+\varepsilon_L\},\\
 g^*&=\max_{j\in C_L}\gamma_t(j),\\
 C_g&=\{f\in V:\gamma_t(f)\ge\gamma^*-\varepsilon_\gamma\}.\end{aligned}
\tag{16}\label{eq:16}
\end{equation}

The sets $C_{\omega }$ and $C_{L}$ contain the candidates retained after overlap and path-length filtering. The tolerances are $\varepsilon _{\omega }=0.03$, $\varepsilon _{L}=1$ m, and $\varepsilon _{\gamma }=0.02$. Environment candidates must satisfy $\gamma _{t}(f)\ge 0.2$ before entering $C_{0}$. The value $\gamma _{t}(f)<0.2$ indicates low potential for additional observations, for example near obstructing furniture or corners. In the implementation, gain comparisons use the score rounded to three decimal places.

When no semantic tier yields a feasible goal, the system prefers higher gain among globally reachable frontiers within 1 m of the shortest available path. Previously visited low-gain frontiers are used as a fallback when regular candidates are insufficient. The filters order evidence coverage, travel cost, and observation value within each semantic tier. The within-tier random selection ablation in Sec. IV retains the semantic hierarchy to isolate the effect of within-tier selection.

\subsection{Active Recheck and Recovery}

A detected candidate can be wrong, and stopping is irreversible: a false acceptance terminates the episode, while a premature rejection discards a plausible target. Rather than treating confirmation as a one-shot decision, we design a recoverable confirmation state that couples candidate verification, stopping, and failure recovery within one control loop. The state has three explicit phases: instance-locked observation (Sec. F.1) maintains a consistent association between the candidate and new observations; proximity-gated stopping (Sec. F.2) issues STOP only when the category, the instance, and the distance all agree; and failure recovery (Sec. F.3) returns control to unfinished exploration when confirmation fails. This design keeps every acceptance and rejection traceable to the evidence that supports it.

\subsubsection{Instance Consistency and Active Observation}

Candidate acceptance requires two related checks: whether the new observation still supports the goal category, and whether it corresponds to the tracked instance. These checks are ordered rather than independent, a candidate that fails the category check is rejected before any instance association is attempted, so that instance-level effort is spent only on category-consistent observations. Prior work incorporates verification or re-perception into navigation~\cite{ref7,ref13,ref31,ref33}; we make the instance check recoverable by maintaining a spatial instance lock that associates new evidence with the earlier evidence and is released when the active recheck fails.At first lock, the system records the planar map projection $q$ as the instance anchor and then approaches the candidate. At time $t$, if the new observation supports the goal category, its projection $q'$ is compared with the anchor. The spatial association must satisfy,

\begin{equation}
\|q'-q\|_2\le\tau_{\mathrm{id}}
\tag{17}\label{eq:17}
\end{equation}

Where, $q'$ and $q$ are planar coordinates, $\| \cdot \| _{2}$ is the Euclidean norm, and $\tau _{\mathrm{id}}=0.75$ m gives the default association tolerance. If either projection lies in unknown space, the distance constraint is temporarily disabled so later observations can refine the location.

The robot obtains a new viewpoint by approaching along an A* path when feasible. If direct approach is restricted, it attempts to observe the candidate from a lateral position with a clear line of sight. When the target is temporarily lost, the robot first adjusts its heading and may return to the most recent visible pose. If the active recheck does not restore tracking, it releases the lock and resumes exploration.

\subsubsection{Confirmation and Stop Control}

Let $p_{t}$ be the current robot position and $q_{t}$ the projected center of the target used in the current active recheck. With $\tau _{t}$ denoting the effective distance threshold for that branch, the proximity condition is

\begin{equation}
C_{\mathrm{dist},t}=\mathbf{1}[\|p_t-q_t\|_2\le\tau_t]
\tag{18}\label{eq:18}
\end{equation}

The indicator $1[\cdot ]$ is 1 when its condition holds and 0 otherwise, and $\| \cdot \| _{2}$ denotes planar Euclidean distance. Appendix C specifies the effective threshold. This distance uses the system's projected target, while the evaluator determines success from task annotations.

When $C_{\mathrm{dist},t}$ equals 1 for the candidate undergoing confirmation, the system enters its stop procedure. The environment evaluator independently determines success under the task definition. The active recheck tests the candidate with fresh observations. Geometric infeasibility, loss of viewpoint, and category rejection trigger recovery. Section IV examines the impact of removing active recheck on task success and path efficiency.

\subsubsection{Failure Recovery}

If a object candidate appears while the robot is traveling to a frontier waypoint, the system saves the remaining path and the associated frontier identity before switching to active recheck. If the active recheck fails, it records the rejected instance to reduce repeated pursuit and resumes exploration. The resulting closed loop uses goal priors to allocate search effort, spatial grounding to constrain execution, active rechecks to assess candidate acceptance, and recovery to continue unfinished exploration. Section IV evaluates these design choices by removing early semantic rejection and active recheck and by randomizing within-tier frontier selection.

\section{Experiments and Evaluation}

\subsection{Experimental Setup and Action Budgets}

We evaluate navigation in Habitat~\cite{ref36} on the ObjectNav validation sets derived from HM3D and Matterport3D~\cite{ref10,ref11}. HM3D-v2 contains 1,000 episodes across 36 scenes and 6 goal categories, and MP3D contains 2,195 episodes across 11 scenes and 21 goal categories. Under the 500-total-action budget, navigation and observation actions both count toward the limit. Under the 500-navigation-action budget, only navigation actions count toward the limit and observation actions are counted separately.

We use local Qwen3-VL-8B-Instruct and GroundingDINO, a 2D occupancy grid at 0.05 m resolution, and A* planning. The pretrained models are used without additional ObjectNav training or fine-tuning. Ablations use the 500-total-action budget. All episodes were run on two NVIDIA RTX 5090 GPU with 32 GB of memory.

\subsection{Evaluation Metrics}

We evaluate Success Rate (SR) and Success weighted by Path Length (SPL)~\cite{ref14}. Let $N>0$ be the number of evaluated episodes. For episode $i$, $S_{i}\in \{0,1\}$ is the evaluator's success indicator. The lengths $p_{i}$ and $l_{i}$ are the actual path and the evaluator's reference shortest path, respectively, in meters. The SPL metric is defined as,

\begin{equation}
\mathrm{SPL}=\frac{1}{N}\sum_{i=1}^N S_i\cdot\frac{l_i}{\max(p_i,l_i)}
\tag{19}\label{eq:19}
\end{equation}

SR is the fraction of successful episodes. SPL weights each success by the ratio of reference shortest path length to actual path length, capped at 1.

\subsection{Comparison with Representative Methods}

\begin{table*}[!t]
\centering\footnotesize
\caption{Comparison with representative ObjectNav methods. SR and SPL are reported in percent.}\label{tab:1}
\setlength{\tabcolsep}{4pt}
\resizebox{\linewidth}{!}{%
\begin{tabular}{lcccccc}
\toprule
Method & Foundation model & API & MP3D SR $\uparrow$ & MP3D SPL $\uparrow$ & HM3D-v2 SR $\uparrow$ & HM3D-v2 SPL $\uparrow$ \\
\midrule
VLFM~\cite{ref4} & BLIP-2 & No & 36.40 & 17.50 & 63.60 & 32.50 \\
ApexNav~\cite{ref33} & DeepSeek-V3 + BLIP-2 & Yes & 39.20 & 17.80 & 76.20 & 38.00 \\
SG-Nav~\cite{ref31} & GPT-4-0613 + LLaVA-1.6 Mistral-7B & Yes & 40.20 & 16.00 & 49.60 & 25.50 \\
BeliefMapNav~\cite{ref34} & GPT-4 + CLIP & Yes & 37.30 & 17.60 & --- & --- \\
OpenFMNav~\cite{ref35} & GPT-4 + GPT-4V & Yes & 37.20 & 15.70 & --- & --- \\
UniGoal~\cite{ref7} & LLaMA-2-7B + LLaVA-1.6 Mistral-7B & No & 41.00 & 16.40 & --- & --- \\
WMNav~\cite{ref32} & Gemini-2.0-Flash & Yes & 45.40 & 17.20 & 72.20 & 33.30 \\
SysNav~\cite{ref12} & Gemini-2.5-Flash & Yes & 50.70 & 18.10 & 80.80 & 37.20 \\
InstructNav~\cite{ref5} & GPT-4V & Yes & --- & --- & 58.0 & 20.9 \\
Ours (500 total actions) & Qwen3-VL-8B (local) & No & 47.56 & 22.29 & 78.50 & 40.10 \\
Ours (500 navigation actions) & Qwen3-VL-8B (local) & No & 54.26 & 23.65 & 82.90 & 40.80 \\
\bottomrule
\end{tabular}}
\end{table*}

Table 1 summarizes SR and SPL on MP3D and HM3D-v2, together with the main foundation models and external API dependencies. We report both action budgets separately. Differences in sensing, geometric assistance, and action accounting should be considered when comparing reported results.

With a budget of 500 total actions, our method achieves 78.50\% SR and 40.10\% SPL on HM3D-v2, exceeding ApexNav by 2.30 and 2.10 percentage points, respectively. Relative to SysNav , SR is 2.30 points lower and SPL is 2.90 points higher. On MP3D, we obtain 47.56\% SR and 22.29\% SPL, exceeding WMNav  by 2.16 and 5.09 points. Relative to SysNav, SR is 3.14 points lower and SPL is 4.19 points higher. Our method attains the highest reported SPL in the table for the total-action setting on both datasets. Goal-related evidence schedules search, and reachability, path cost, and geometric information gain guide frontier selection. By concentrating search on supported directions with lower travel cost, this design offers an explanation for the observed advantage in success-weighted path efficiency. The ablations examine these mechanisms within our own system.

With 500 navigation actions, SR/SPL reaches 82.90\%/40.80\% on HM3D-v2 and 54.26\%/23.65\% on MP3D. Compared with the total-action budget, SR and SPL increase by 4.40 and 0.70 percentage points on HM3D-v2 and by 6.70 and 1.36 points on MP3D. These differences show that counting observations against the same limit reduces the actions available for continued search in simulation. A 360-degree camera could provide wider coverage per observation and reduce body rotations in a physical system. Its effect on navigation requires a controlled real-robot comparison.

\subsection{Ablation of Closed-Loop Mechanisms}

\begin{table}[!t]
\centering\footnotesize
\caption{Module ablation on HM3D-v2 with 500 total actions.}\label{tab:2}
\setlength{\tabcolsep}{4pt}
\resizebox{\linewidth}{!}{%
\begin{tabular}{lcccc}
\toprule
Configuration & SR (\%) & SPL (\%) & $\Delta$SR & $\Delta$SPL \\
\midrule
Full method & 78.5 & 40.1 & --- & --- \\
Without active recheck & 68.0 & 36.5 & $-$10.5 & $-$3.6 \\
Without early semantic rejection & 51.1 & 24.7 & $-$27.4 & $-$15.4 \\
 Within-tier frontier randomselection & 74.6 & 35.9 & $-$3.9 & $-$4.2 \\
\bottomrule
\end{tabular}}
\end{table}

Table 2 compares the full method and three module ablations on HM3D-v2 under a budget of 500 total actions. The full method achieves 78.5\% SR and 40.1\% SPL. The variants remove active recheck, remove early semantic rejection, or select frontiers randomly within a semantic tier while retaining the original tier order.

\textbf{Active recheck.} Disabling the active recheck lowers SR to 68.0\% and SPL to 36.5\%, decreases of 10.5 and 3.6 percentage points. New observations during approach let the system verify category and instance consistency, correct initial recognition errors, and resume exploration when the active recheck fails. The result highlights the importance of reliable confirmation after candidate discovery.

\textbf{Early semantic rejection.} Removing this mechanism reduces SR and SPL to 51.1\% and 24.7\%, decreases of 27.4 and 15.4 percentage points. This is the largest drop on both metrics among the tested variants. By incorporating spatial and semantic evidence into exploration and VLM Candidate Verification, the module helps the agent allocate limited actions to promising hypotheses and preserves opportunities to find the goal.

\begin{figure}[!t]
\centering
\includegraphics[width=.85\linewidth]{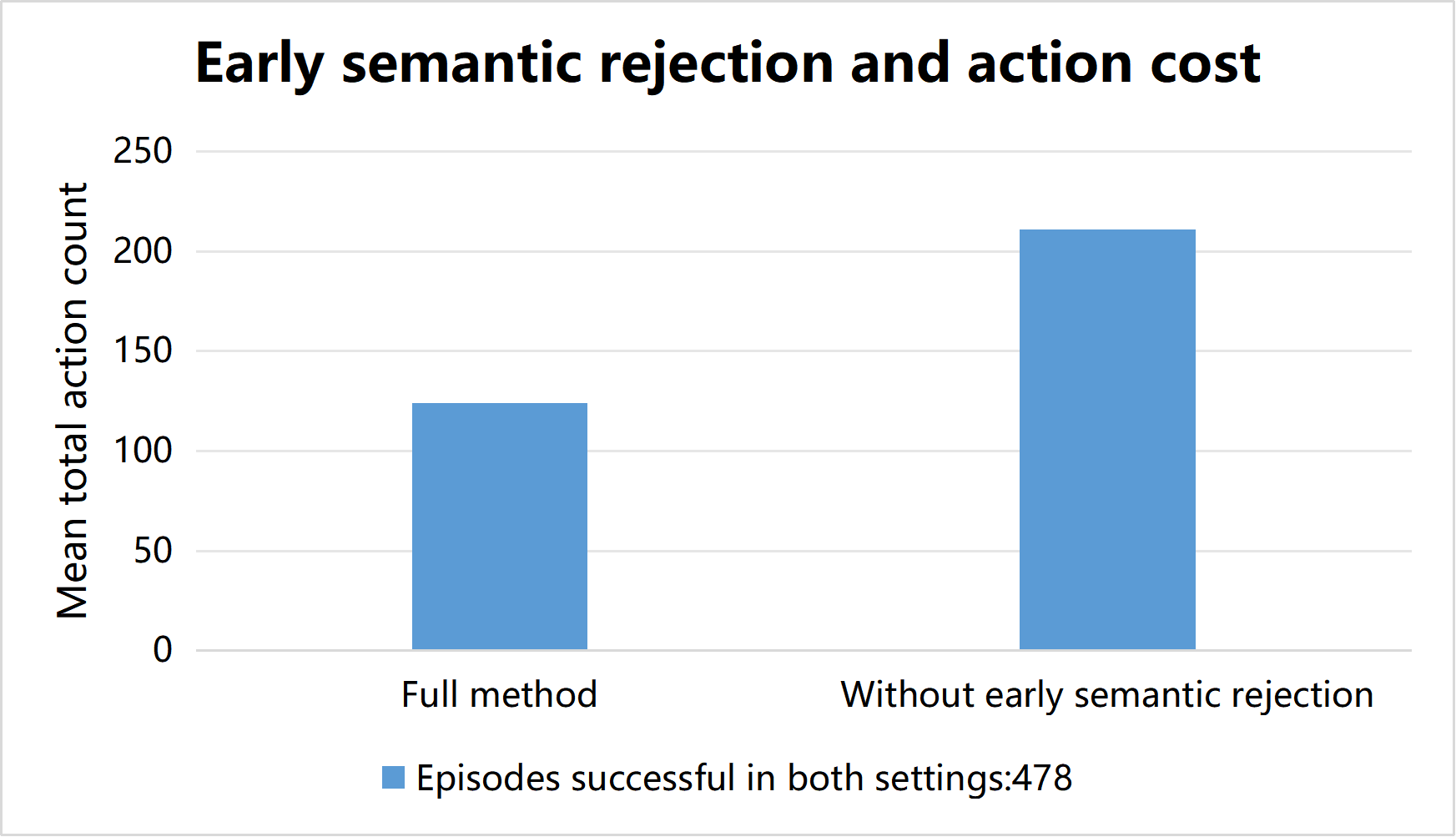}
\par\smallskip
\includegraphics[width=.85\linewidth]{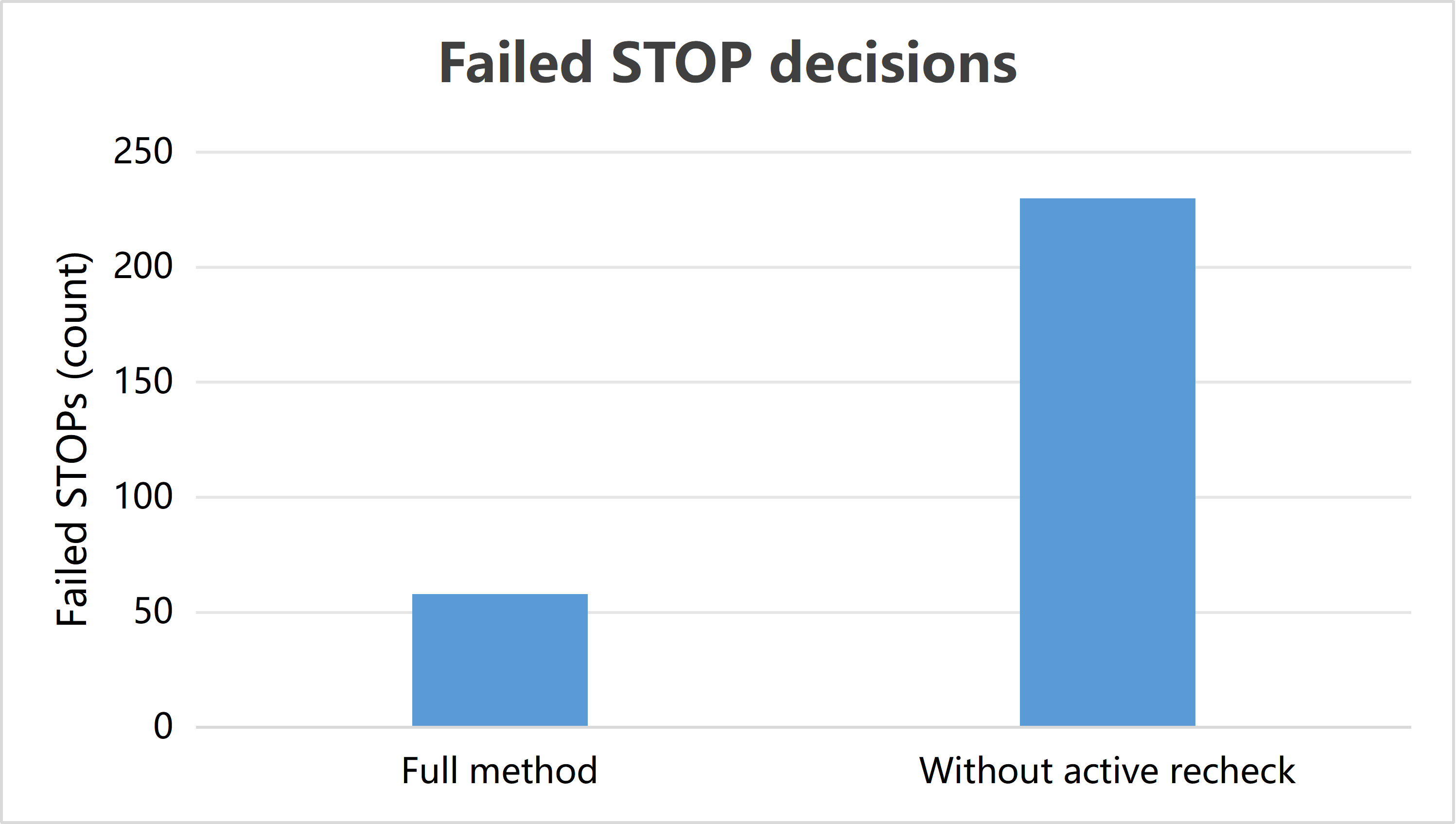}
\caption{Ablation diagnostics: action cost and failed STOP decisions. Top: Among 478 episodes completed by both configurations, disabling early semantic rejection increases the mean total action count from 124 to 211. Bottom: Habitat judges 58 STOP decisions in the full method and 230 without active recheck as failures.}\label{fig:4}
\end{figure}

\textbf{Within-tier frontier selection.} Replacing geometric filtering with random selection decreases SR and SPL to 74.6\% and 35.9\%, decreases of 3.9 and 4.2 percentage points. The semantic hierarchy prioritizes cue types, while geometric selection compares individual frontiers by coverage, travel cost, and observation gain. Random selection produces a smaller SR drop but a larger SPL drop than removing active recheck, indicating that the choice of frontier within a fixed semantic tier affects navigation efficiency.

Removing early semantic rejection or active recheck causes a larger SR decline than randomizing within-tier selection. We examine the two mechanisms through action expenditure on jointly successful episodes and stop decisions within the action budget. We summarizes both diagnostics, as shown in Figure 4.

\textbf{Early semantic rejection and action cost.} Among the 478 episodes completed successfully by both methods, disabling early semantic rejection increases the mean total action count from 124 to 211, approximately 70\%. Thus, even on the same successfully completed episodes, the ablated system needs more actions to complete the task.

\textbf{Active recheck and stop reliability.} Habitat marks 58 episodes as failed after STOP for the full method, compared with 230 when active recheck is disabled. The increase in failed stop decisions is consistent with the role of the active recheck: use new observations to reassess the candidate and continue exploration if the evidence is insufficient.

\subsection{Comparison Across Vision-Language Models}

\begin{table}[!t]
\centering\footnotesize
\caption{Comparison of vision-language models on HM3D-v2 with 500 total actions.}\label{tab:3}
\setlength{\tabcolsep}{4pt}

\begin{tabular}{lcc}
\toprule
Model & SR (\%) & SPL (\%) \\
\midrule
Qwen3-VL-2B & 67.4 & 33 \\
Qwen3-VL-4B & 76.1 & 38.9 \\
Molmo2-ER-4B & 71.9 & 36.2 \\
Qwen3-VL-8B & 78.5 & 40.1 \\
Qwen3-VL-32B (NF4 4-bit) & 76.7 & 38.1 \\
\bottomrule
\end{tabular}
\end{table}

Table 3 compares VLMs within the same navigation framework on HM3D-v2 under the 500-total-action budget. Qwen3-VL-2B, Qwen3-VL-4B, and Qwen3-VL-8B achieve SR/SPL of 67.4\%/33.0\%, 76.1\%/38.9\%, and 78.5\%/40.1\%, respectively. Molmo2-ER-4B achieves 71.9\%/36.2\%, and Qwen3-VL-32B with NF4 4-bit quantization achieves 76.7\%/38.1\%.

Qwen3-VL-8B yields the highest SR and SPL among the tested configurations. Its SR exceeds the next highest, the quantized 32B configuration, by 1.8 percentage points, and its SPL exceeds the next highest, Qwen3-VL-4B, by 1.2 points. Both metrics improve across the Qwen3-VL-2B, 4B, and 8B configurations. The 32B configuration also changes quantization, so its result cannot isolate the effect of scale. The 4B configuration trails 8B by 2.4 points in SR and 1.2 points in SPL. Its comparable simulation performance with fewer parameters makes it a candidate for onboard deployment on robots with limited compute and memory.

\begin{table*}[!t]
\centering\footnotesize
\caption{VLM cognition calls and inference time on HM3D-v2.}\label{tab:4}
\setlength{\tabcolsep}{4pt}

\begin{tabular}{lccccc}
\toprule
Model & Precision & Total calls & Calls/ep. & s/call & s/ep. \\
\midrule
Qwen3-VL-2B & FP16 & 5,150 & 5.15 & 5.57 & 28.68 \\
Qwen3-VL-4B & FP16 & 4,936 & 4.94 & 2.30 & 11.36 \\
Qwen3-VL-8B (Full) & FP16 & 4,818 & 4.82 & 3.43 & 16.52 \\
Qwen3-VL-32B & NF4 4-bit & 5,362 & 5.36 & 9.22 & 49.42 \\
Molmo2-ER-4B & FP16 & 4,912 & 4.91 & 4.21 & 20.66 \\
\bottomrule
\end{tabular}
\end{table*}

Table 4 reports cognition calls and inference time over 1,000 episodes per configuration. Mean time per call is computed over all cognition calls, while mean cognition time per episode is computed over all episodes. Qwen3-VL-4B has the lowest measured cognition time per episode (11.36 s), 31.2\% below the full 8B configuration (16.52 s), despite averaging slightly more calls (4.94 vs. 4.82). The difference therefore comes from shorter calls. The 32B NF4 configuration averages 49.42 s per episode. These measurements cover cognition inference and do not represent end-to-end navigation latency.

\subsection{Real-robot object navigation}

\begin{figure}[!t]
\centering
\includegraphics[width=1\linewidth]{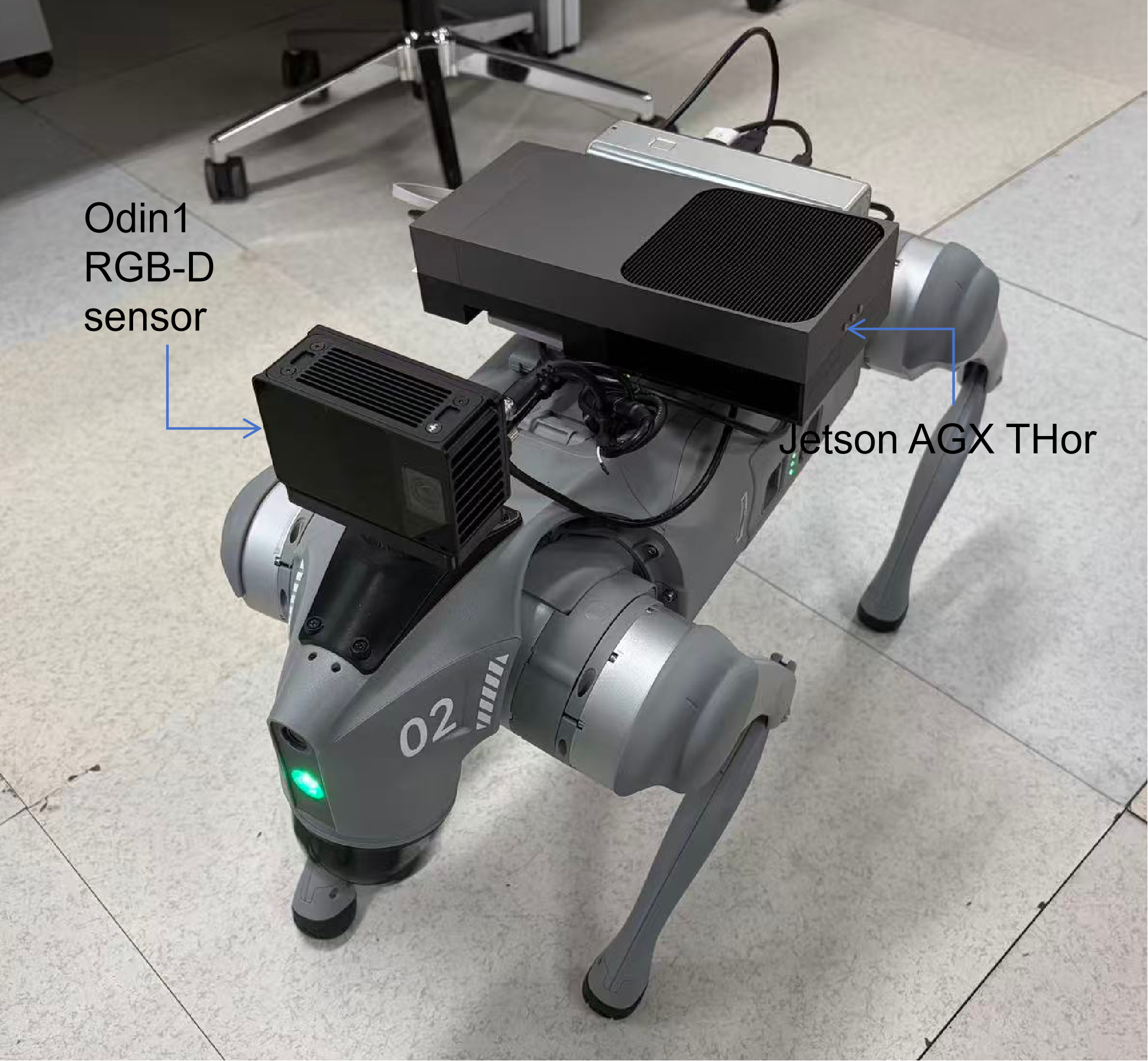}
\caption{The quadruped robot Unitree Go2. The robot is equipped with an Odin1 RGB-D sensor, and the selected processor is the Jetson AGX Thor.}\label{fig:5}
\end{figure}

We deployed the framework on a quadruped robot Unitree Go2 to examine its feasibility in a physical environment. Figure 5 shows the experimental platform. VLM-based semantic inference runs locally on a Thor edge computing device mounted on the robot. The remaining navigation components also execute onboard, including object detection, semantic evidence grounding, frontier selection, active recheck, and motion execution. This setup supports local operation throughout the navigation loop.

We conducted several object goal navigation trials with different target categories. These trials examine whether the robot can connect semantic observations to exploration goals, approach a detected candidate, and perform an active recheck before stopping. We report representative execution sequences as qualitative evidence of feasibility. The trials were not designed to estimate aggregate SR or SPL, and their results are interpreted at the level of the observed navigation behaviors.

\begin{figure*}[!t]
\centering
\includegraphics[width=1\linewidth]{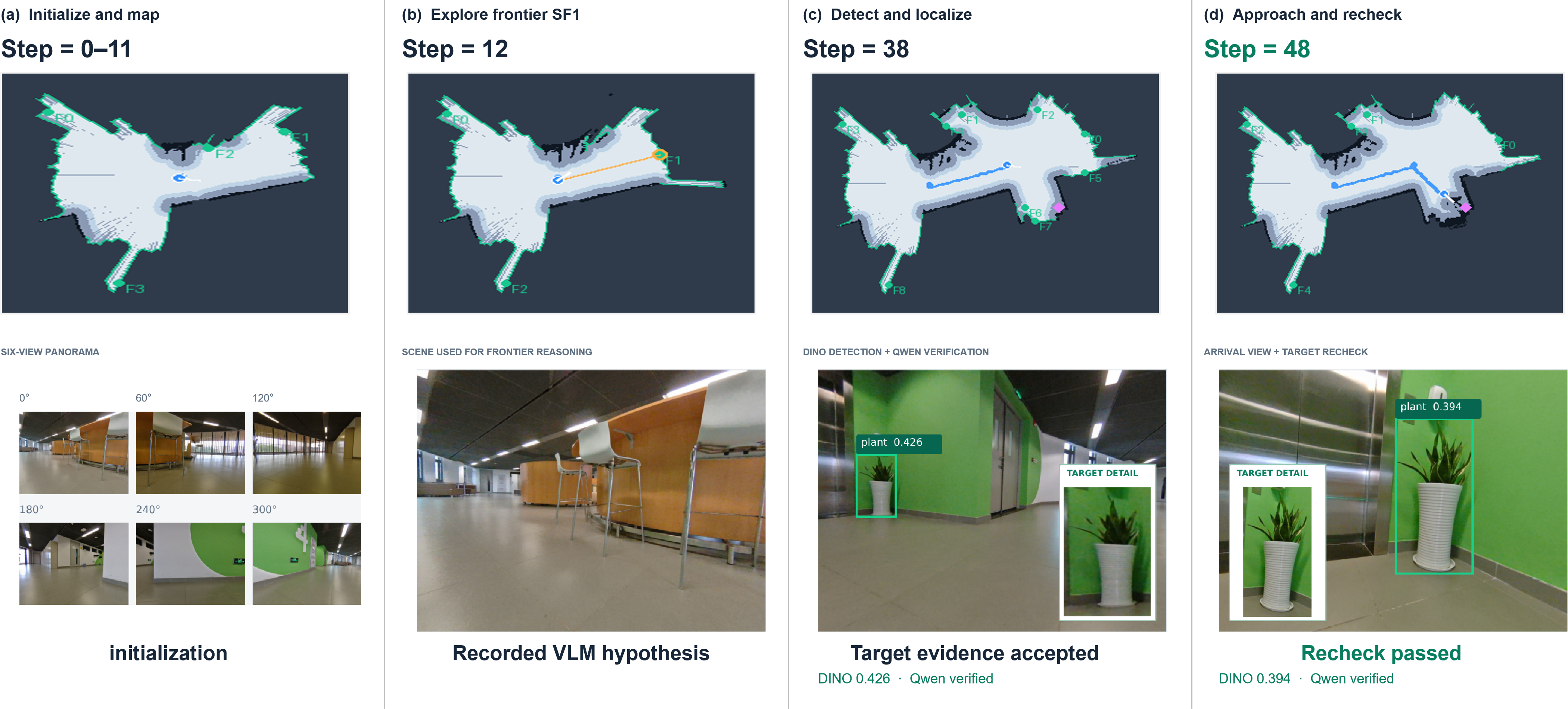}
\caption{Real-robot object navigation. Plant search on GO2, from panoramic initialization to target recheck}\label{fig:6}
\end{figure*}

Figure 6 illustrates a trial with ``plant'' as the target category. The robot first performs a panoramic scan and constructs an initial occupancy map. Semantic inference associates evidence with frontiers to guide exploration. As the robot moves toward the selected frontier, object detection proposes a plant candidate, which is accepted by VLM Candidate Verification. The candidate is then projected onto the map to support approach path planning. After approaching the candidate, the robot acquires a new observation and performs an active recheck before entering the stop procedure. The recorded distance between the robot and the projected target location at this stage is approximately 1.19 m.For real-world navigation, we set the stopping distance threshold to 1.5 m, compared with 1.0 m in Habitat, to maintain a safe distance from the target.

This sequence demonstrates that the framework can connect semantic evidence, geometric exploration, candidate assessment, and stopping in an onboard physical implementation. In future work, we will conduct repeated trials across a wider range of environments to characterize robustness in real-world settings.

\section{Conclusion}

We presented a closed-loop ObjectNav framework that uses goal-conditioned semantic evidence to decide when to detect the target, where to explore, and whether to stop or resume search. Early semantic rejection schedules routine detection based on cues in the current observations. Bearing, visibility, and path feasibility constrain how these cues are associated with map frontiers, while geometric filtering selects among frontiers within the same semantic tier. During approach, an instance-locked active recheck uses fresh observations to reassess the candidate's category and spatial identity. The robot stops only after the candidate is confirmed and the proximity condition is met. If confirmation fails, it releases the instance lock and resumes exploration, returning to the interrupted frontier path when it remains feasible. Without additional ObjectNav policy training, the framework achieved SR/SPL of 78.50\%/40.10\% on HM3D-v2  under a budget of 500 total actions. Ablation studies on HM3D-v2 confirm the contributions of early semantic rejection, within-tier geometric frontier selection, and active recheck to overall navigation performance.Onboard trials with a Unitree Go2 provided qualitative evidence that the framework can execute the navigation loop on a physical robot.

Future work will examine when additional observations justify their cost. We will investigate whether uncertainty in the available semantic cues can guide the choice between running detection and acquiring another view, particularly in occluded or mixed-use spaces. We will also conduct repeated robot trials across layouts and target categories to test whether wider-field sensing reduces scanning rotations and whether smaller onboard VLMs reduce end-to-end latency while maintaining reliable stopping.

\clearpage
\setcounter{section}{6}
\section{Appendix}

\subsection{Occupancy Grid Construction}

The map is updated online from synchronized depth and pose. Let $(u,v)$ be the pixel coordinates, $d$ the depth, $f_{x},f_{y}$ the focal lengths, and $c_{x},c_{y}$ the principal point. The camera axes point right, up, and backward. We back-project the pixel to camera coordinates and transform the resulting point to world coordinates using camera tilt and the current base pose.

\begin{equation}
p_{\mathrm{cam}}=\begin{pmatrix}\dfrac{(u-c_x)d}{f_x}\\
[4pt]-\dfrac{(v-c_y)d}{f_y}\\
[4pt]-d\end{pmatrix}
\tag{A1}\label{eq:A1}
\end{equation}

\begin{equation}
p_w=R_t(R_{\mathrm{tilt}}p_{\mathrm{cam}}+(0,h_c,0)^T)+t_t
\tag{A2}\label{eq:A2}
\end{equation}

Here, $R_{\mathrm{tilt}}$ is the camera tilt rotation, $h_{c}$ is its mounting height, and $R_{t}$ and $t_{t}$ are the base-to-world rotation and translation. Let $p_{w}=(x_{w},y_{w},z_{w})^{T}$ be the world point, $(x_{0},z_{0})$ the map origin, and $s=0.05$ m the grid resolution. Within the map bounds, the row and column indices are

\begin{equation}
i=\left\lfloor\frac{z_w-z_0}{s}\right\rfloor,\quad j=\left\lfloor\frac{x_w-x_0}{s}\right\rfloor
\tag{A3}\label{eq:A3}
\end{equation}

The default valid depth range is $0.10<d<4.00$ m. A grid cell is marked occupied if at least $8$ points in the current frame fall in that cell with base-relative heights in $[0.05,1.00]$ m. Free-space evidence comes from valid depth rays truncated at confirmed obstacles. In the persistent fusion mode, obstacle evidence takes precedence and ordinary free-space evidence updates unknown cells. The robot's traversed trajectory provides additional free-space evidence. Planning uses an obstacle-inflated map.

\subsection{Object Detection Configuration}

The system prompts GroundingDINO with the target category. The default candidate threshold is $\tau _{d}=0.30$ for routine recognition. A detection score must exceed the threshold used for that call.

\subsection{Target Confirmation Thresholds}

Let $d_{a}$ be the configured approach distance, $s$ the grid resolution, $k$ the additional grid-cell allowance, and $\varepsilon _{w}$ the waypoint follower's arrival tolerance. Defaults are $d_{a}=1.10$ m, $s=0.05$ m, $k=1$, and $\varepsilon _{w}=0.25$ m. The base threshold includes grid quantization tolerance. At-waypoint verification also includes the follower tolerance and a half-cell allowance.

\begin{equation}
\tau_{\mathrm{base}}=\max\left(1,\left\lceil\frac{d_a}{s}\right\rceil+k\right)s+\frac{\sqrt{2}s}{2}
\tag{C1}\label{eq:C1}
\end{equation}

\begin{equation}
\tau_{\mathrm{reach}}=\tau_{\mathrm{base}}+\varepsilon_w+\frac{s}{2}
\tag{C2}\label{eq:C2}
\end{equation}

With these defaults, $\tau _{\mathrm{base}}\approx 1.185$ m and $\tau _{\mathrm{reach}}\approx 1.460$ m. Once the distance between the robot and the projected target satisfies $\tau _{\mathrm{reach}}$, the system attempts to advance by approximately one third of the remaining distance, subject to the approach controls. This final adjustment brings the robot closer to the target and reduces the chance of failing the evaluator's proximity condition.


\begin{thebibliography}{99}

\bibitem{ref1} Erik Wijmans et al. DD-PPO: Learning Near-Perfect PointGoal Navigators from 2.5 Billion Frames. arXiv:1911.00357, 2019.

\bibitem{ref2} Devendra Singh Chaplot, Dhiraj Gandhi, Abhinav Gupta, and Ruslan Salakhutdinov. Object Goal Navigation using Goal-Oriented Semantic Exploration. arXiv:2007.00643, 2020.

\bibitem{ref3} Santhosh Kumar Ramakrishnan, Devendra Singh Chaplot, Ziad Al-Halah, Jitendra Malik, and Kristen Grauman. PONI: Potential Functions for ObjectGoal Navigation with Interaction-free Learning. arXiv:2201.10029, 2022.

\bibitem{ref4} Naoki Yokoyama, Sehoon Ha, Dhruv Batra, Jiuguang Wang, and Bernadette Bucher. VLFM: Vision-Language Frontier Maps for Zero-Shot Semantic Navigation. arXiv:2312.03275, 2023.

\bibitem{ref5} Yuxing Long, Wenzhe Cai, Hongcheng Wang, Guanqi Zhan, and Hao Dong. InstructNav: Zero-shot System for Generic Instruction Navigation in Unexplored Environment. arXiv:2406.04882, 2024.

\bibitem{ref6} Shouwei Ruan, Liyuan Wang, Caixin Kang, Qihui Zhu, Songming Liu, Xingxing Wei, and Hang Su. From reactive to cognitive: brain-inspired spatial intelligence for embodied agents. arXiv:2508.17198, 2025.

\bibitem{ref7} Hang Yin, Xiuwei Xu, Linqing Zhao, Ziwei Wang, Jie Zhou, and Jiwen Lu. UniGoal: Towards Universal Zero-shot Goal-oriented Navigation. arXiv:2503.10630, 2025.

\bibitem{ref8} Shilong Liu et al. Grounding DINO: Marrying DINO with Grounded Pre-Training for Open-Set Object Detection. arXiv:2303.05499, 2023.

\bibitem{ref9} Qwen Team. Qwen3-VL: Official repository and deployment documentation. \url{https://github.com/QwenLM/Qwen3-VL}. Accessed 2026-10-19.

\bibitem{ref10} Santhosh Kumar Ramakrishnan et al. Habitat-Matterport 3D Dataset (HM3D): 1000 Large-scale 3D Environments for Embodied AI. NeurIPS Datasets and Benchmarks, 2021. arXiv:2109.08238.

\bibitem{ref11} Angel Chang et al. Matterport3D: Learning from RGB-D Data in Indoor Environments. 3DV, 2017. doi: 10.1109/3DV.2017.00081.

\bibitem{ref12} Haokun Zhu et al. SysNav: Multi-Level Systematic Cooperation Enables Real-World, Cross-Embodiment Object Navigation. arXiv:2603.06914, 2026. \url{https://arxiv.org/abs/2603.06914}

\bibitem{ref13} Hanrui Chen, Liqi Yan, Qifan Wang, Jianhui Zhang, Fangli Guan, and Pan Li. Chain-of-Search: Parameter-Efficient Reasoning for Zero-Shot Object Navigation. Proceedings of the AAAI Conference on Artificial Intelligence, 2026. \url{https://ojs.aaai.org/index.php/AAAI/article/view/37150}

\bibitem{ref14} Dhruv Batra et al. ObjectNav Revisited: On Evaluation of Embodied Agents Navigating to Objects. arXiv:2006.13171, 2020.

\bibitem{ref15} Yuke Zhu et al. Target-driven Visual Navigation in Indoor Scenes using Deep Reinforcement Learning. arXiv:1609.05143, 2016.

\bibitem{ref16} Saurabh Gupta et al. Cognitive Mapping and Planning for Visual Navigation. CVPR, 2017. \url{https://arxiv.org/abs/1702.03920}

\bibitem{ref17} Heming Du, Xin Yu, and Liang Zheng. VTNet: Visual Transformer Network for Object Goal Navigation. ICLR, 2021. arXiv:2105.09447.

\bibitem{ref18} Ram Ramrakhya, Eric Undersander, Dhruv Batra, and Abhishek Das. Habitat-Web: Learning Embodied Object-Search Strategies from Human Demonstrations at Scale. CVPR, 2022. arXiv:2204.03514.

\bibitem{ref19} Ram Ramrakhya et al. PIRLNav: Pretraining with Imitation and RL Finetuning for ObjectNav. CVPR, 2023. arXiv:2301.07302.

\bibitem{ref20} Karmesh Yadav et al. OVRL-V2: A Simple State-of-Art Baseline for ImageNav and ObjectNav. arXiv:2303.07798, 2023.

\bibitem{ref21} Shizhe Chen, Thomas Chabal, Ivan Laptev, and Cordelia Schmid. Object Goal Navigation with Recursive Implicit Maps. IROS, 2023. arXiv:2308.05602.

\bibitem{ref22} Jiazhao Zhang et al. 3D-Aware Object Goal Navigation via Simultaneous Exploration and Identification. CVPR, 2023, pp. 6672--6682.

\bibitem{ref23} Sixian Zhang et al. Imagine Before Go: Self-Supervised Generative Map for Object Goal Navigation. CVPR, 2024, pp. 16414--16425.

\bibitem{ref24} Samir Yitzhak Gadre et al. CoWs on Pasture: Baselines and Benchmarks for Language-Driven Zero-Shot Object Navigation. arXiv:2203.10421, 2022. Earlier title: CLIP on Wheels.

\bibitem{ref25} Junting Chen et al. How To Not Train Your Dragon: Training-Free Embodied Object Goal Navigation with Semantic Frontiers. RSS, 2023. arXiv:2305.16925.

\bibitem{ref26} Kaiwen Zhou et al. ESC: Exploration with Soft Commonsense Constraints for Zero-shot Object Navigation. ICML, 2023. arXiv:2301.13166.

\bibitem{ref27} Vishnu Sashank Dorbala, James F. Mullen Jr., and Dinesh Manocha. Can an Embodied Agent Find Your Cat-Shaped Mug? LLM-Guided Exploration for Zero-Shot Object Navigation. IEEE Robotics and Automation Letters, 9(5):4083--4090, 2024. arXiv:2303.03480.

\bibitem{ref28} Yihan Cao et al. CogNav: Cognitive Process Modeling for Object Goal Navigation with LLMs. arXiv:2412.10439v3, 2025.

\bibitem{ref29} Mobin Habibpour and Fatemeh Afghah. History-Augmented Vision-Language Models for Frontier-Based Zero-Shot Object Navigation. arXiv:2506.16623, 2025.

\bibitem{ref30} Matthew Chang et al. GOAT: GO to Any Thing. arXiv:2311.06430, 2023.

\bibitem{ref31} Hang Yin, Xiuwei Xu, Zhenyu Wu, Jie Zhou, and Jiwen Lu. SG-Nav: Online 3D Scene Graph Prompting for LLM-based Zero-shot Object Navigation. NeurIPS, 2024. arXiv:2410.08189.

\bibitem{ref32} Dujun Nie et al. WMNav: Integrating Vision-Language Models into World Models for Object Goal Navigation. IROS, 2025. arXiv:2503.02247.

\bibitem{ref33} Mingjie Zhang et al. ApexNav: An Adaptive Exploration Strategy for Zero-Shot Object Navigation with Target-centric Semantic Fusion. arXiv:2504.14478, 2025.

\bibitem{ref34} Zibo Zhou, Yue Hu, Lingkai Zhang, Zonglin Li, and Siheng Chen. BeliefMapNav: 3D Voxel-Based Belief Map for Zero-Shot Object Navigation. Advances in Neural Information Processing Systems, vol. 38, pp. 92526--92554, 2025. doi: 10.52202/085713-2782.

\bibitem{ref35} Yuxuan Kuang, Hai Lin, and Meng Jiang. OpenFMNav: Towards Open-Set Zero-Shot Object Navigation via Vision-Language Foundation Models. Findings of the Association for Computational Linguistics: NAACL 2024, pp. 338--351, 2024. doi: 10.18653/v1/2024.findings-naacl.24.

\bibitem{ref36} Manolis Savva et al. Habitat: A Platform for Embodied AI Research. ICCV, 2019, pp. 9339--9347. doi: 10.1109/ICCV.2019.00943.

\end{thebibliography}
\end{document}